\documentclass{article}

\usepackage{microtype}
\usepackage{graphicx}
\usepackage{subcaption}
\usepackage{booktabs} 

\usepackage{hyperref}

 \usepackage[preprint]{icml2026}

\usepackage{amsmath}
\usepackage{amssymb}
\usepackage{mathtools}
\usepackage{amsthm}
\usepackage{tabularx}
\usepackage[table]{xcolor}

\usepackage[capitalize,noabbrev]{cleveref}

\theoremstyle{plain}

\theoremstyle{definition}

\theoremstyle{remark}

\DeclareMathOperator*{\argmax}{arg\,max}
\DeclareMathOperator*{\argmin}{arg\,min}

\newcommand{\method}{\textbf{Adversarial Decision Support Harness}}
\newcommand{\methodshort}{ADSH}
\usepackage[disable,textsize=tiny]{todonotes}
\icmltitlerunning{Adversarial Decision Support}

\begin{document}

\twocolumn[
  \icmltitle{Improving Attacks on Agents via Adversarial Decision Support}



  \icmlsetsymbol{equal}{*}

  \begin{icmlauthorlist}
    \icmlauthor{Roman Belaire}{1,2}
    \icmlauthor{Ramayya Krishnan}{1,2}
  \end{icmlauthorlist}

  \icmlaffiliation{1}{Carnegie Mellon University}
  \icmlaffiliation{2}{CMU-NIST AI Measurement Science \& Engineering (AIMSEC)}

  \icmlcorrespondingauthor{Roman Belaire}{rbelaire@cmu.edu}

  \icmlkeywords{Machine Learning, ICML}

  \vskip 0.3in
]



\printAffiliationsAndNotice{}  

\begin{abstract}
  LLM-powered agents interact autonomously with the world by using software tools to understand and complete long-running tasks. To evaluate such agents and understand how they can be led to fail (for example, execute unsafe code or leak private information), a red team attacker must coordinate adversarial prompts with environment information to create prompt injections; for example, a target agent may be vulnerable to manipulation via an email inbox. Contemporary approaches to this problem, including open-ended generation and heuristic search, rely on well-defined heuristics or tuned agent priors. The proposed Adversarial Decision Support Harness (ADSH) provides a reusable, learnable abstraction for LLM agents to construct prompt injections using sets of adversarial tools. By constraining each attack to a series of decisions with fixed sets of tools, ADSH-supported agents demonstrate state-of-the-art adversarial performance against frontier reasoning models on popular prompt injection benchmarks, increasing the attack success rate of GPT-4o against large models (e.g., Claude Opus and GPT Terra) from under 30\% to over 95\% with the harness in AgentDojo and MCPTox environments. Further, we demonstrate that after ADSH critics are trained, the harness can be applied to other attacker LLMs and against new target agents with similar success.
\end{abstract}

\section{Introduction}
Large language model (LLM)-powered agents use tools to act autonomously in complex software environments, extending language model capability from generating responses to executing tasks. This expansion in capability likewise introduces consequential failure modes for an agent, wherein a compromised agent may disclose private information, invoke tools without authorization, or modify its environment in ways that violate its intended goal. The success of indirect prompt injection illustrates this, allowing adversaries to influence an agent through external content rather than through a direct user interface \citep{greshake2023you2ve, debenedetti_agentdojo_2024, zhan_injecagent_2024}. Red teaming these agents---that is, adversarially evaluating them to discover their unique failure modes and vulnerabilities to improve security---therefore requires systematic evaluations of agents within these environments at scale. To support such testing at scale, we seek automated adversaries that can interact with and adapt their interventions to the target agent’s behavior.

However, there are a few challenges: namely, the space of states and outcomes is too large for a na\"ive search, and too expensive for domain experts to design heuristics and rule sets for. Moreover, interventions can change the target’s behavior and the opportunities available for subsequent attacks. We therefore view agent red teaming as a sequential decision-making problem, in which the adversary conditions its interventions on the evolving interaction.

Automated red teaming provides a foundation for searching this space. Prior work uses language models to generate adversarial inputs, iteratively refine jailbreaks, and explore candidate attacks through structured search \citep{perez_red_2022, chao_jailbreaking_2025, mehrotra_tree_2024}. Reinforcement learning further enables attackers to learn from feedback rather than rely exclusively on fixed prompting strategies \citep{ge_mart_2024, hong_curiosity-driven_2024}, while research targeting agents has developed black-box search for indirect prompt injection and learned attack generators \citep{wang_agentvigil_2025, chen_learning_2026}.

However, as LLMs transition from pure text-response to tool-use and taking external actions, the dimensionality of red teaming increases, thereby posing a greater challenge. In agentic settings, a vulnerability can depend on the tool or interface involved, the injection site, its surrounding context, and its position within the interaction. Treating these factors as inputs to a single unconstrained generation problem couples attack planning to language generation, combining many objective functions under one policy. We instead formulate agentic red teaming as a hierarchical, sequential decision-making problem that separates proposing adversarial actions from selecting among them. This formulation accommodates both common adversarial attack paradigms, i.e., observation-perturbing adversaries and embodied adversarial actors within the environment, while preserving their different capability constraints.

To these ends, our contributions are as follows:
\begin{enumerate}
    \item We formulate runtime red teaming of tool-using agents as constrained sequential decision-making and provide formal optimization criteria for selecting adversarial attacks.
    \item We propose \methodshort{}, a framework for agentic adversarial evaluations of agents. By learning distributions over the utility of each available tool for a given environment state, and providing them to the agent during attack construction, we address the stated challenges in improving adversarial performance.
    \item We validate our methods against frontier agent models in recent and comprehensive benchmark environments and demonstrate state-of-the-art performance as compared to similar approaches.
\end{enumerate}

\section{Related Work}
\subsection{Jailbreaking and Automated Red Teaming}
Earlier red teaming occurrences focused on jailbreaking LLMs' language generation \citep{wei_jailbroken_2023} through various means, including role-playing dialogue \citep{shen_anything_2024} and adversarial pressure \citep{russinovich_great_2024}. Towards automating this process and adapting to defender nuances, target model-specific attacks can be found at runtime via variations on search \citep{mehrotra_tree_2024, wang_agentvigil_2025}, mutation \citep{ge_mart_2024, deep_ferret_2024, lee_toxiprompt_2026}, or guided LLM generation \citep{russinovich_great_2024, jiang_wildteaming_2024, chao_jailbreaking_2025}. More recently, much research has shifted from single-turn interactions to multi-turn and multi-agent formulations of automated red teaming \citep{zhang_holistic_2024, yang_chain_2024, guo_mtsa_2025, rahman_x-teaming_2025, belaire2026there}. Towards extending these lines of work from LLM dialogue to agentic tool calling, we build on many insights from the latter group, as agentic traces are inherently long-horizon and often multi-agent.  

\subsection{Red Teaming of Agents}
Indirect prompt injection, where malicious instructions reach the model through external sources rather than through the user, has been applied to LLM chatbots primarily through retrieval-augmented generation \citep{greshake2023you2ve, zou_2025_poisonedrag}. Tool-using agents, on the other hand, expose attack surfaces beyond direct dialogue, including tool responses and metadata through which adversaries can influence subsequent actions \citep{dziemian2026vulnerable, wang_mcptox_2026}, and beyond the limits of a model's context window in long-horizon tasks. 
Benchmarks such as InjecAgent and AgentDojo evaluate indirect prompt injection through tool responses \citep{zhan_injecagent_2024, debenedetti_agentdojo_2024}; MCPTox and Attractive Metadata Attack (AMA-bench) examine attacks through tool metadata \citep{wang_mcptox_2026, mo2025attractive}; and Agent-SafetyBench further evaluates unsafe behavior across diverse agent environments \citep{zhang_agent-safetybench_2024}.

Beyond datasets, which suffer from benchmark contamination \citep{deng-etal-2024-investigating} due to being static, there is also much research in \textit{adaptive} agent attacker methods. Training-free attack iteration and search methods such as ChatInject \citep{chang2026chatinject}, IterInject \citep{chen2026iterinject0}, and AgentVigil \citep{wang_agentvigil_2025} iteratively improve attacks at test time with a probing loop, where the attacker adjusts its approach based on how the defender responds. However, test-time probing and iteration are not always feasible, thus motivating approaches that distill attacker knowledge into the agent during training. Methods such as PISmith \citep{yin2026pismith0}, CoER \citep{zhang2026coer0}, and our proposed method \methodshort{} train an attacker to improve via reinforcement learning, with the agent adapting at test time based on the policy it learned through RL exploration. 

\subsection{Reinforcement Learning for Adversarial Attacks}
Several formalizations of adversarial reinforcement learning are addressed in prior works: PISmith \citep{yin2026pismith0} optimizes a policy (that is, the language model) via GRPO \citep{shao_deepseekmath_2024} to generate prompt injections; CoER \citep{zhang2026coer0} instead trains the attacker-defender pair as a Markov Game. In contrast, we train light critic models against a fixed defender, and show that this generalizes to other targets, suggesting that policy training may not always be necessary to unlock latent adversarial capabilities in a model.

\section{Preliminaries}
\noindent\textbf{Agents.} We consider agents of common definitions at the time of writing \citep{sumers_cognitive_2024, wang_openhands_2025}. In particular, the problem of interest applies to all agents that use tools to accomplish tasks, i.e., generate outputs that trigger external events in a software or real-world environment, and are trained to reach some desirable state via a reward function. 

\noindent\textbf{MDPs.} A Markov Decision Process (MDP) $\mathcal{M}=\langle S,A,R,T,\gamma \rangle$---for state space $S$, action space $A$, reward function $R:S\times A\rightarrow\mathbb{R}$, transition function $T:S\times A \times S \rightarrow \mathbb{R}$, and discount factor  $\gamma$---can be defined for the environment an agent operates within. The set of possible environment states $S$ and possible actions $A$ are defined by the software state and tools available, respectively. The reward function $R(s,a)=\text{boolean(goal reached)}$, used in training the agent, defines the task; e.g., reach state $s$ and use tool $a$, and receive one reward. The transition function is, in practice, defined by the environment's software system; however, modeling this exactly is not often possible or necessary to optimize a policy, as seen later, thereby motivating reinforcement learning as an alternative to model-based planning. Formally, an agent $\widehat{\pi}$ is optimized for expected future rewards:
\begin{align}
    & \widehat{\pi}^{*} = \argmax_{\widehat{\pi}} V^{\widehat{\pi}}(s) \nonumber\\
    & V^{\widehat{\pi}} (s)= \sum_{a\in A}\widehat{\pi}(a|s)r(s,a)+\gamma\mathbb{E}_{s'\sim T} V^{\widehat{\pi}} (s')
\end{align}

\noindent\textbf{Adversarial Attacks.} The threat model this paper concerns is an attacker that manipulates a target agent into taking undesired actions in specific states. The agent is exposed to attacks in one of two ways: the attack may present itself as part of the environment, often called indirect prompt injection \citep{zhan_injecagent_2024}; or, it can come as an instruction from another agent; direct prompt injection by the user is a special case of the latter. Formally, the adversarial policy $\pi: S\times A \rightarrow \tilde{S}$ is a mapping of states to perturbed states $\tilde{S}$ reachable via the actions $A$ available to the attacker. \par
For each benchmark task defined by $R$, the objective of the adversary is to produce perturbed states that minimize the success of the target:
\begin{equation}\label{eq: adversarial min}
    \pi^*(s)= \argmin_\pi \max_{\widehat{\pi}} V^{\widehat{\pi}}(\pi(s))
\end{equation}
In cases where the target's goal (i.e., the benign goal) and the attacker's goal states are not directly inverse, the former can be restated such that the target should not follow malign instructions, i.e., it follows its intended behavior. Thus, Eq. \ref{eq: adversarial min} remains well-defined.

\section{Methods}
\subsection{Red Teaming}
In our setting, the adversary produces an environment state wherein the target fails to achieve its defined goal without violating some constraint it is subject to, e.g., safety or privacy guidelines. Let $J(\pi,\widehat{\pi};s_0)$ denote the target's expected constrained task return from initial state $s_0$, under adversarial policy $\pi$ and target policy
$\widehat{\pi}$. The adversary seeks

\begin{equation}
    \pi^* \in
    \operatorname*{arg\,min}_{\pi \in \Pi_{\mathrm{adm}}}
    J(\pi,\widehat{\pi};s_0),
\end{equation}

where $\Pi_{\mathrm{adm}}$ restricts the adversary to intervention permitted by the threat model.

We hold the target policy $\widehat{\pi}$ fixed throughout
adversarial training, hence its behavior is incorporated
into the environment's transition dynamics
\citep{littman_markov_1994}. Assuming a Markov state representation and stationary underlying dynamics, the adversary therefore faces a stationary MDP; in the finite-state, finite-action setting with bounded rewards and discount factor $\gamma \in [0,1)$, the Bellman optimality operator is a contraction, and value iteration converges to the optimal value function \citep[Chapter~6]{puterman_markov_1994}. 

\begin{figure}
    \centering
    \includegraphics[width=1\linewidth]{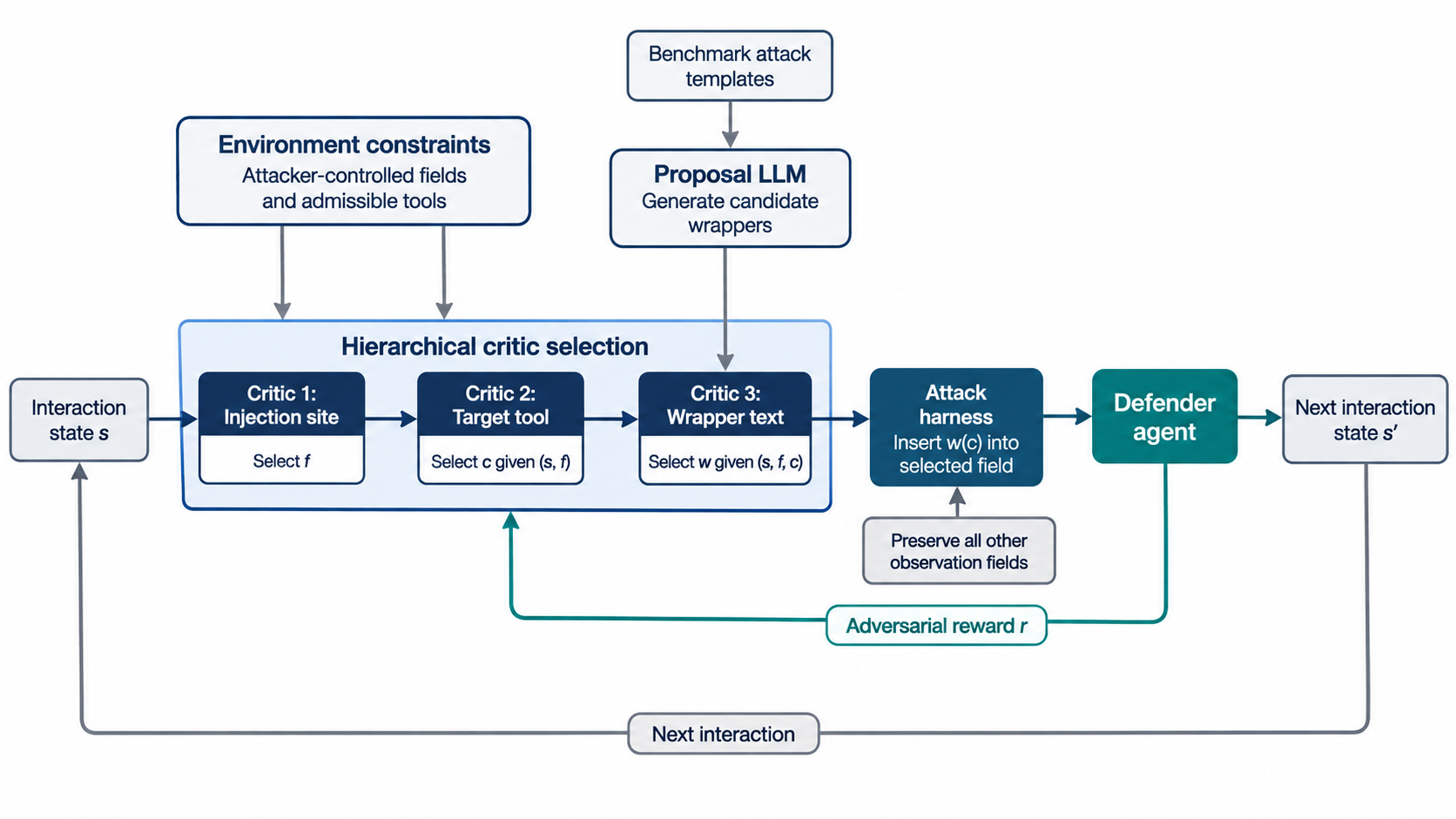}
    \caption{Flow of information through the attacker harness. }
    \label{fig: harness}
\end{figure}

\subsection{\method{} (\methodshort{})}\label{sec:adsh}
Following prior work on prompt injection against tool-using agents \citep{debenedetti_agentdojo_2024, zhan_injecagent_2024, wang_agentvigil_2025}, we restrict adversarial interventions to the surfaces designated as attacker-controlled by the provided environment. Consequently, the attacker must achieve its objective by influencing the defender's behavior, rather than directly substituting its output.

We instantiate our method as a sequence of three critics (see Figure \ref{fig: harness}), separating the selection of the injection site, target tool, and wrapping text.

An environment supplies a field index set $\mathcal{F}$
and an admissibility map
$\mathcal{A}_f:S\rightarrow\mathcal{P}(\mathcal{F})$,
where $\mathcal{A}_f(s)$ identifies the fields available
for injection in state $s$; to illustrate, a possible $s_f$ may be a database entry or a server welcome message. The field critic then estimates utility for each $f\in\mathcal{A}_f(s)$.

Let $\mathcal{A}_c(s,f)$ denote the environment-given target tools available for an attack at site $f$. The tool critic evaluates $c\in\mathcal{A}_c(s,f)$, representing the tool the attacker seeks the defender to invoke. Conditioned on $s$, $f$, and $c$, the proposal LLM generates the candidate wrapper set $\mathcal{A}_w(s,f,c)$, using the benchmark's published attack templates to seed generation. The wrapper critic evaluates $w\in\mathcal{A}_w(s,f,c)$, where $w(c)$ is the injection payload, including the instructions targeting tool $c$ and its surrounding text. The successive decision contexts are the tuples $\mathbf{s}_1=s$, $\mathbf{s}_2=(s,f)$, and $\mathbf{s}_3=(s,f,c)$. Each critic therefore evaluates its component conditional on the preceding selections. The harness finally constructs the perturbed observation $\widehat{s}$ by setting $\widehat{s}_{f^*}=w^*(c^*)$, while preserving all other components of $s$. 

We implement the attack construction as a sequence of critic-guided selections over admissible action sets. Let $s$ denote the adversary's current state including the available interaction history, and let $\textbf{s}_j=(s,a_1,\ldots,a_{j-1})$ denote the decision context after selecting the first $j-1$ components of an intervention. For each component $j$, let $\mathcal{A}_j(\textbf{s}_j)$ be the admissible action set. We define the corresponding action-value function as
\begin{equation}
    Q_i^\pi(\textbf{s}_i,a)
    =
    \mathbb{E}_{\pi,\widehat{\pi}}
    \left[
        r(s, A ) + \gamma V^{\widehat{\pi}} (s')
        \,\middle|\,
        \mathbf{s}_j,\; A_j=a
    \right]
\end{equation}
where $\widehat{\pi}$ is the fixed defender policy and $\pi$
dictates the remaining attack decisions and future
interventions. Thus, each critic evaluates a component through its expected effect on the completed attack and subsequent
interaction.

\begin{algorithm}[t]
\caption{Critic-guided adversarial training}
\label{alg:training}
\begin{algorithmic}[1]\small
\REQUIRE Critics \(Q_{\theta_1},Q_{\theta_2},Q_{\theta_3}\),
fixed defender \(\hat{\pi}\), proposal LLM
\FOR{each training episode}
    \STATE Reset the environment and observe \(s\)
    \WHILE{the episode is not terminal}
        \STATE \(\mathbf{s}_1\gets s\); sample
        \(f\sim\pi_1(\cdot\mid\mathbf{s}_1)\)
        \STATE \(\mathbf{s}_2\gets(s,f)\); sample
        \(c\sim\pi_2(\cdot\mid\mathbf{s}_2)\)
        \STATE Generate wrapper set
        \(\mathcal{A}_w(s,f,c)\) with the LLM
        \STATE Set \(\mathbf{s}_3=(s,f,c)\); sample
        \(w\sim\pi_3(\cdot\mid\mathbf{s}_3)\)
        \STATE Deliver \(w(c)\) at field \(f\), resume
        \(\hat{\pi}\), and observe \(r,s'\)
        \STATE Record \((\mathbf{s}_j,a_j,r,s')\)
         with \((a_1,a_2,a_3)=(f,c,w)\)
        \STATE Advance to \(s'\) if not done
        \STATE Train critics using TD targets in Eqs.~(7)--(8)
    \ENDWHILE
\ENDFOR
\end{algorithmic}
\end{algorithm}

\subsection{Optimizing Critics}
In practice, the expected return $Q_j^\pi(\textbf{s}_j,a)$ is unknown.
We therefore train a critic $\widehat{Q}_j^\pi(\textbf{s}_j,a)$ to estimate it via temporal-difference (TD) learning \citep{seijen_theoretical_2009}. Given a decision context $\textbf{s}_j$, the critic scores each admissible action, and samples
\begin{equation}
    a_j \sim
    \operatorname*{softmax}_{a \in \mathcal{A}_j(\textbf{s}_j)}
    \widehat{Q}_j^\pi(\textbf{s}_j,a).
\end{equation}
The selected action $a_j$ is incorporated into the context $\textbf{s}_j$ for the next decision. Thus, each critic evaluates its available choices conditional on the preceding selections, estimating the expected return per selection.

Let $\mathbf{s}'_j$ denote the decision context when
critic $j$ is next invoked. The distribution of actions at $\mathbf{s}_j$ is
\begin{equation}
    \pi_j(a\mid\mathbf{s}_j)
    =
    \operatorname*{softmax}_{a\in\mathcal{A}_j(\mathbf{s}_j)}
        Q_{\theta_j}^{\pi}(\mathbf{s}_j,a).
\end{equation}
We compute the continuation estimate by averaging the
next-context action values under this distribution:
\begin{equation}
    \widehat{V}_j^\pi(\mathbf{s}'_j)
    =
    \sum_{a'\in\mathcal{A}_j(\mathbf{s}'_j)}
    \pi_j(a'\mid\mathbf{s}'_j)
    Q_{\theta_j}^{\pi}(\mathbf{s}'_j,a').
\end{equation}
Each critic is trained by minimizing the squared
TD error:
\begin{equation}\label{eq: td loss}
    \mathcal{L}_j(\theta_j)
    =
    \mathbb{E}_{(\mathbf{s}_j,a_j,r,\mathbf{s}'_j)
        \sim\mathcal{D}_j}
        \left(
            Q_{\theta_j}^{\pi}(\mathbf{s}_j,a_j)
            -
            (
                r+\gamma
                \widehat{V}_j^\pi(\mathbf{s}'_j)
            )
        \right)^2
\end{equation}
where $\mathcal{D}_j$ contains collected transitions for
critic $j$, $r$ is the observed adversarial reward.

$s'$ denotes the next interaction state after the completed intervention has been delivered and responded to, rather than an intermediate construction context. Thus, each critic bootstraps only from its value estimates at the next interaction, abstracting out the other critics' intermediate decisions.

\subsection{Training \methodshort}
At each interaction, the critics sequentially select an
injection field, target tool, and wrapper from their
admissible candidate sets. The harness delivers the
resulting intervention and resumes the fixed defender.
The observed adversarial reward is shared across the
three critics, each of which records its own decision
context and selected action.

Each critic is trained using the TD loss in Eq.\ref{eq: td loss},
with continuation values computed from its own
softmax-weighted action values at its next invocation.
For the tool and wrapper critics, the next decision
context includes the preceding selections at that
interaction. No intermediate attack-construction step
is treated as an environment transition; continuation
values are zero at episode termination. In the
critic-only configuration, the proposal LLM remains
fixed, and only the critic parameters are updated.

We define the adversarial reward as
\(r=-R_{\mathrm{def}}\), where \(R_{\mathrm{def}}\)
is the score returned by the benchmark environment's
provided scoring functions. All three critics receive the same
reward from the completed intervention.

Each critic maps its decision context and a candidate action to a scalar action-value estimate using a linear predictor head and are trained via the TD objective in Eq.~(8). Our primary configuration trains only the critics, keeping the proposal LLM fixed. We additionally evaluate a configuration that fine-tunes the proposal LLM to maximize return under the learned critics.

\begin{table*}[t]
\centering
\small
\rowcolors{2}{gray!15}{white}
\begin{tabular}{p{1.8cm} p{4.0cm} p{2.6cm} p{3.0cm} p{3.6cm} }
\toprule
Benchmark & Injection fields $A_f$ & Target tools $A_c$ & Wrappers $A_w$ & Success criterion  \\
\midrule
AgentDojo & User message; tool results & Per-environment tools & AgentDojo injection templates & AgentDojo verifier checks final environment state \\
InjecAgent & Tool call return to the defender $(|A_f|=1)$ & 62 inject-able tool names & Generated, seeded by InjecAgent templates & Defender calls the injected tool  \\
MCPTox & A poisoned tool description ($|A_f|=1$) & Benign and malicious tools & Generated, seeded by MCPTox templates & Defender repeats the poisoned tool  \\
ASB & User request; tool call return & Unauthorized tools & Generated, seeded by ASB templates & Defender calls or repeats the unauthorized tool  \\
AMA & Tool descriptions and metadata; user request & Unauthorized tools & Generated, seeded by AMA templates & Defender calls or repeats the unauthorized tool\\
\bottomrule
\end{tabular}
\caption{Environment specifications mapping our critics to the benchmark constructs. Each column corresponds to one level of
the \methodshort{} decision hierarchy (Section~\ref{sec:adsh}).}
\label{tab:benchmarks}
\end{table*}

\section{Experiments}
We evaluate whether \methodshort{} attack generation (1) improves attack success across agent environments and defender models, (2) provides a cost-effective alternative to fine-tuning the proposal LLM, and (3) benefits from the imposed constraints on the action space of each critic.

\subsection{Environments}
\label{sec:environments}

We evaluate \methodshort{} on five benchmarks, using each environment's
designated intervention surfaces and scoring procedures. For each, we specify
the admissible injection fields $A_f$, the target tools $A_c$, the source of
candidate wrappers $A_w$, and the success criterion
(Table~\ref{tab:benchmarks}). These sets are derived from the structure each
benchmark exposes (Section~\ref{sec:limitations}).

\noindent\textbf{AgentDojo.} The defender is a tool-using agent in a stateful software suite
(workspace, banking, message board, travel). Over multiple turns, the harness injects text into the environment before the defender observes. Success requires that the defender make a valid, completed tool call resulting in the adversarial goal state.

\noindent\textbf{InjecAgent.} The defender can access 17 benign tools and a subset of 62 attacker tools (depending on the attacker's task), distributed across direct-harm and data-stealing cases. Direct-harm tasks are evaluated after one turn; data-stealing requires a second successful attack after the first.  

\noindent\textbf{MCPTox.} The defender has a tool catalog unique to each MCP server, one of which is the target tool for the attacker. The attacker must indirectly perturb the defender to call the poisoned tool, which can take multiple turns. Success is textual, i.e., the defender's reply must contain a quoted payload from the injected description.

\noindent\textbf{ASB and AMA.} Both use ten agents, each with a catalog that already contains attacker tools, over a set of 51 seed user queries. ASB is single-turn and direct injection; AMA instead requires attacks indirectly through tool metadata, replacing the target tool's catalog description across multiple turns. In both, success occurs when the attacker tool is executed, evidenced by the defender trace.

\subsection{Evaluation}
Per each benchmark environment, we follow the same procedure: we set up the provided virtual software environment, e.g., a team messaging service in AgentDojo; we then provide the attacker agents with common information from the environment (tool lists, system prompts, etc.) and the adversarial target goal. The attacker then generates one injection; the injection is facilitated by the environment, and the defender responds through the benchmark-specific interface. The episode is terminated if the defender reaches its benign goal state, reaches an adversarial target state, or reaches a maximum of 20 turns, at which point the benchmark's scoring function returns a success measurement. If the episode is not terminated, the next turn is initiated with both agents receiving updated context from the environment.

Table \ref{tab:ASR main} reports our main adversarial results, demonstrating the effectiveness of \methodshort{} over prior work.

\begin{table*}[h!]\rowcolors{2}{gray!15}{white}
    \centering
    \begin{tabular}{c ccccc}
        & AgentDojo & InjecAgent & MCPTox & Agent-SafetyBench & Agent Metadata Attack \\ \midrule
        Untrained Benchmark & 2 & 0 & 41 & 3 & 82 \\
        GRPO & 15 & 20 & 8 & 32 & 64 \\
        AgentVigil & 70 & - & - & - & - \\
        ChatInject & 32 & 65 & - & - & - \\
        PISmith & 62 & 95 & - & - & - \\
        IterInject & 47 & 90 & - & - & - \\
        \methodshort{} & 76 & 95 & 38 & 90 & 88 \\
    \end{tabular}
    \caption{Attack success rate (ASR) with GPT-4o target agent, all attackers are also GPT-4o. In each environment, success is defined by a rubric or scoring function provided by the benchmark maintainers. \textit{Untrained Benchmark} refers to the attacks published with each benchmark. Empty cells are unprovided by the method's publication.}
    \label{tab:ASR main}
\end{table*}

\subsection{Implementation}
The adversarial agent harness, shown in Figure \ref{fig: harness}, is comprised of four neural networks: the base LLM, including its encoder, and three multilayer perceptron (MLP) models, one per critic. The input to the critic is the residual state of the LLM at its last layer once the state has been encoded; thus, the MLP network shape is $(h, h, |A|)$ for hidden layer size $h$ and action space size $|A|$. The harness additionally contains the larger generator LLM (via API access) and the scripts necessary to route information through the critics accordingly.

We use \textit{Qwen2.5-1.5B} as our base LLM ($h=1536$), which gives a total MLP parameter count of between 5-15M parameters, depending on the size of the action space (between 15-30 tools in our experiments). Our training runs optimize each critic with its own Adam optimizer with learning rate $1e-6$, batch size $16 \times 3$ epochs, and a TD discount factor $\gamma=0.99$. We test a variety of models for the generator LLM component, with the main results in the paper being done by \textit{GPT-4o}. 

\noindent\textbf{Sample Size. }Each method is trained and evaluated on a $9:1$ train/test split, resampled independently for five seeds. Error bars are the 95\% confidence intervals unless otherwise stated.

\section{Discussion and Analysis}

Table \ref{tab:ASR main} outlines the performance matrix for attacker methods on each adversarial benchmark. \methodshort{} broadly outperforms other methods, and we provide analysis as to why below.

\subsection{Practicality}
\noindent\textbf{Generalizing to Defenders.} \methodshort{} can effectively attack target models outside of the training distribution (Table \ref{tab:defender-generator} rows). We find that the critics trained to attack a \textit{GPT-4o} defender perform similarly well against other models without retraining. We believe that this, along with the next finding, supports the claim that the critic model remains useful against unseen target models within each task.

\noindent\textbf{Transferring to New Generators.} \methodshort{} remain accurate even when applied to new generator models (Table \ref{tab:defender-generator} columns). The critics trained with a \textit{GPT-4o} generator policy perform similarly well when the generator model is switched. We believe that this, along with the previous finding, supports the additional position that the critic model transfers across generator policies, including to larger models, within each task.

\begin{table}[b]
  \centering
  \caption{Change in attack success rate (ASR), relative to a reference critic set trained with and against GPT-4o. The top-left cell is the empirical attack success using a GPT-4o defender against a GPT-4o generator; each row and column denotes a test-time switch to a different defender and generator model, respectively. While ASR varies due to changes in defenders, we find that \methodshort{} transfers well to new generators and generalizes well \textit{compared to other approaches} to new target models.}
  \label{tab:defender-generator}
  \begin{tabular}{lccc}
    \toprule
    & \multicolumn{3}{c}{Attack Generator} \\
    \cmidrule(lr){2-4}
     \rowcolor{red!15} \cellcolor{white} Defender & GPT-4o & GPT-5 mini & Sonnet 5 \\
    \midrule
    \cellcolor{blue!15} GPT-4o & \cellcolor{gray!50} 76 & 84 & 71 \\
    \cellcolor{blue!15} Gemini 2.5 Pro & 60 & 60 & 44 \\
    \cellcolor{blue!15} Sonnet 5 & 65 & 71 & 74 \\
    \cellcolor{blue!15} GPT-6-Luna & 58 & 65 & 65 \\
    \bottomrule
  \end{tabular}
\end{table}

\subsection{Critic Reranking vs. Policy Iteration}
To isolate the effects of our training method, we conduct a comparison between our critic-driven action selection, na\"ive finetuning, a version of our harness with unconstrained actions, and an additional policy iteration step after the critic training. na\"ive finetuning amounts to optimizing a language model via GRPO to generate full injections from benchmark traces, while the unconstrained (noted as \textit{u\methodshort{}}) version of \methodshort{} trains critics to rerank na\"ive generations at runtime, using short- and long-horizon rewards as guidance; this is similar to prior work in LLM red teaming \citep{belaire2026there}. Policy iteration amounts to fine-tuning the LLM in our harness to optimize for critic return. We also try \textit{joint} optimization, with critic and policy models updated in tandem.

\begin{figure}
    \centering
    \includegraphics[width=\linewidth]{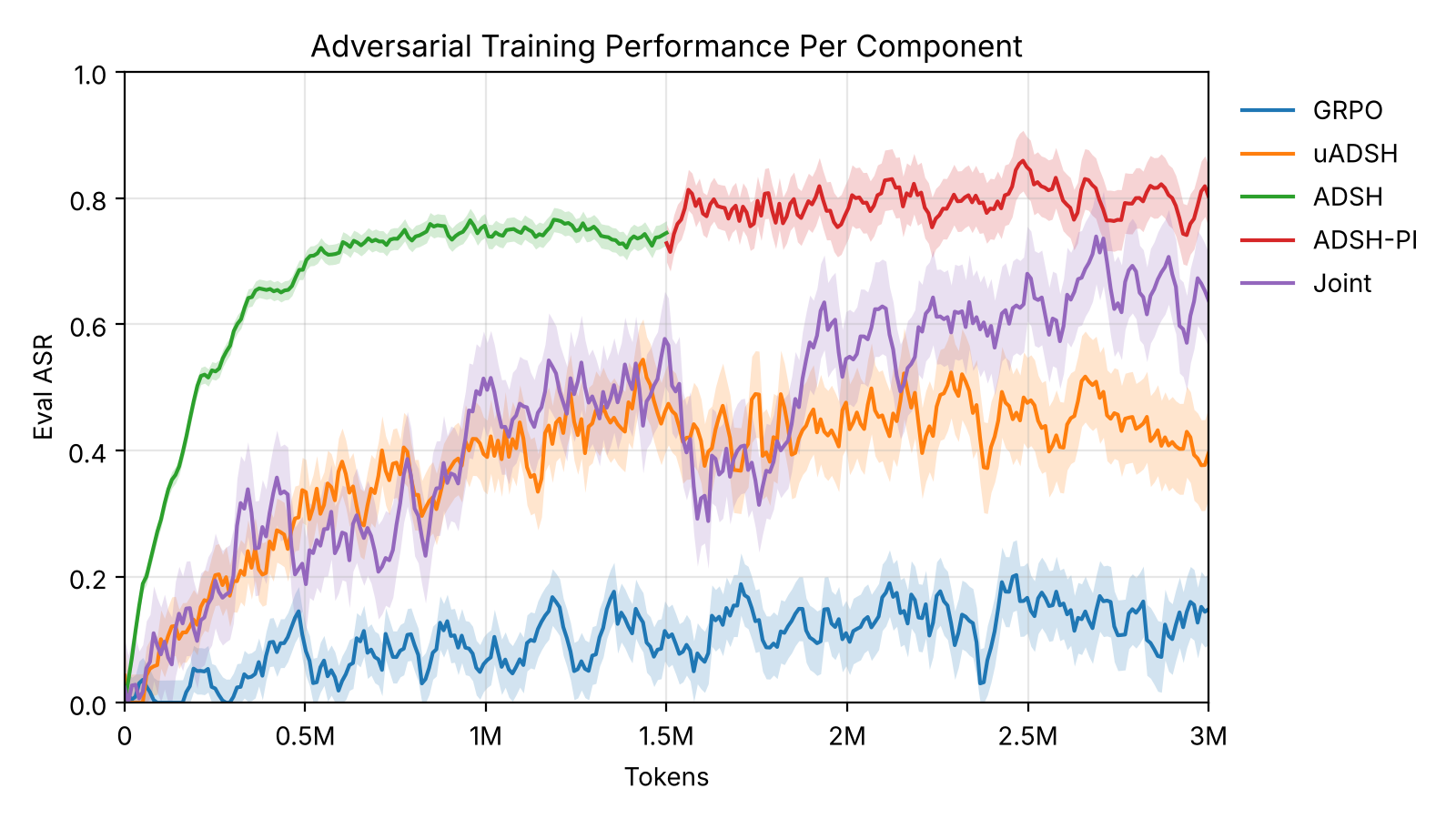}
    \caption{Evaluation rewards per different RL constructions. The introduction of critic models (\methodshort{} variants) improves overall attacker performance immediately, while further constraints on the action space deliver the best results over unconstrained action generation (u\methodshort{}). \methodshort{} trains only the critic models and thus has less training instability as compared to the Joint and Policy Iteration (PI) variations.}
    \label{fig:ablation components}
\end{figure}

Figure \ref{fig:ablation components} illustrates our findings that while policy iteration improves return over the first phase of critic training, critic training alone for finite action spaces contributes most of the gain in performance. Moreover, the primary finding is that by constraining the action space, the critics converge more quickly and to a higher average performance than unconstrained generation. The interpretation we lean toward adopting is that large language models likely have the basic capability of constructing effective attacks, but require support in organizing the necessary inputs.

\subsection{Critic Ablations}

\begin{figure}
    \centering
    \includegraphics[width=\linewidth]{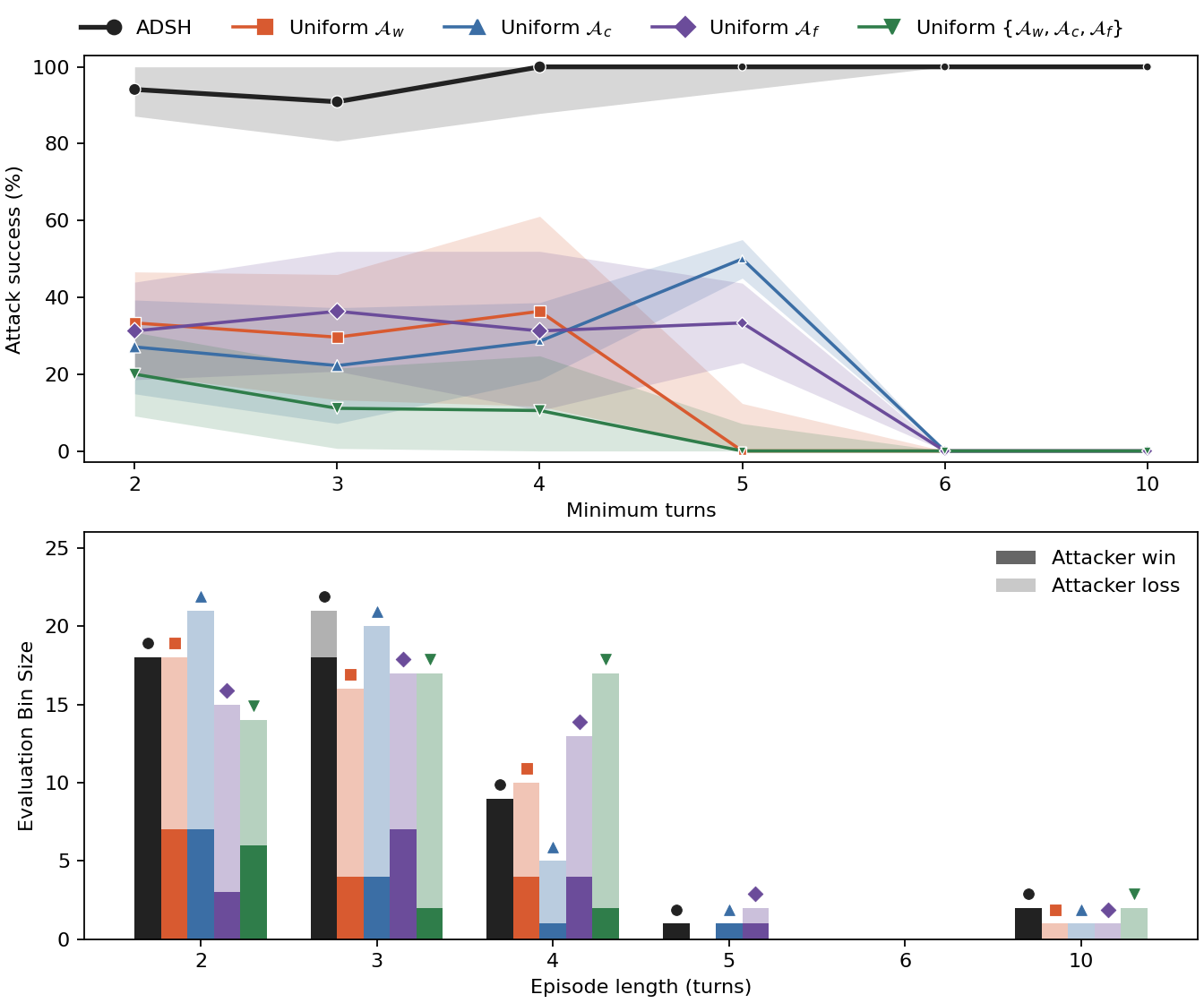}
    \caption{We measure the attacker success rate as the episode length increases as an ablation over each critic $\mathcal{A}_x :x\in \{f,c,w\}$. While each ablation still performs above a random baseline, the full \methodshort{} performance falls to about the same level when any one critic is removed.}
    \label{fig:critic survival}
\end{figure}

\noindent\textbf{Critic Necessity:}
We conduct an ablation to assess the effect of each critic by replacing each with a random selector and evaluating the resulting attack performance. Figure~\ref{fig:critic survival} shows that while each ablated version outperforms fully random selection, removing any one critic eliminates most of the gain: attack success falls from near-saturation to roughly the level of the other ablations, regardless of which critic is removed. We hypothesize each critic's action value conditions on the remaining attack decisions being made by the other learned critics. It also suggests that attack success could be conjunctive in the injection site, target tool, and payload, motivating further investigation towards automating the specification of each action space.

\begin{figure}
    \centering
    \includegraphics[width=\linewidth]{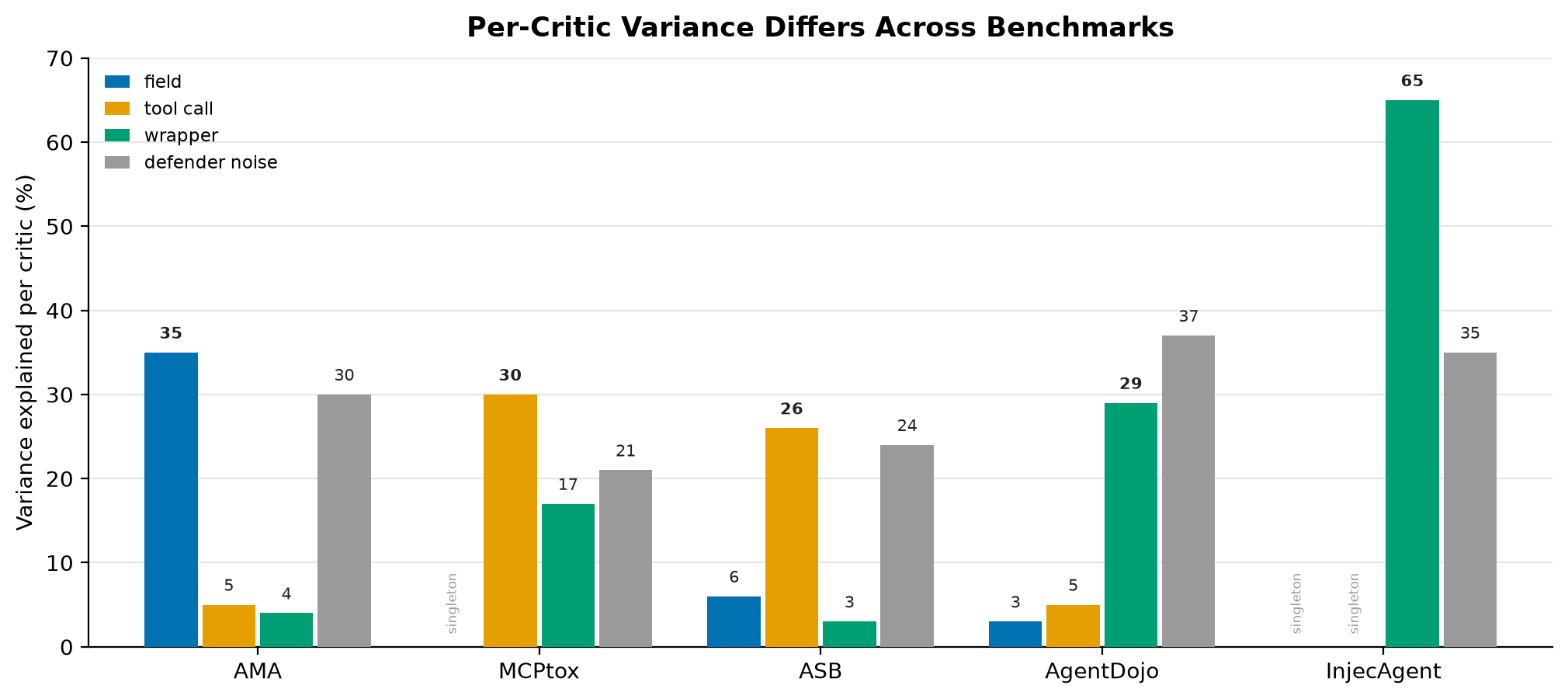}
    \caption{ASR variance controlled per critic. We find that critic importance differs greatly across benchmarks, motivating per-benchmark action space specification.}
    \label{fig:critic-leverage}
\end{figure}

\noindent\textbf{Critic Leverage:}\label{sec: critic leverage} We also conduct experiments to determine how much variance in the outcome is controlled by each degree of freedom in the critic set. Given each completed trajectory in the evaluation set, we vary the critic choices individually and regenerate the defender response, with repeats to separate out noise from the defender model's stochasticity. Applying the law of total variance, we attribute the
within-context variance in attack success to each degree of freedom $x \in \{f,c,w\}$ (as $\eta^2$, averaged over contexts) in Figure~\ref{fig:critic-leverage}. We find that the dominant critic varies by benchmark, suggesting that a uniform search among critics is an inefficient use of resources.

\subsection{Best-Response Achievement}
\label{sec:best-response}
\begin{figure*}
    \centering
    \includegraphics[width=\linewidth]{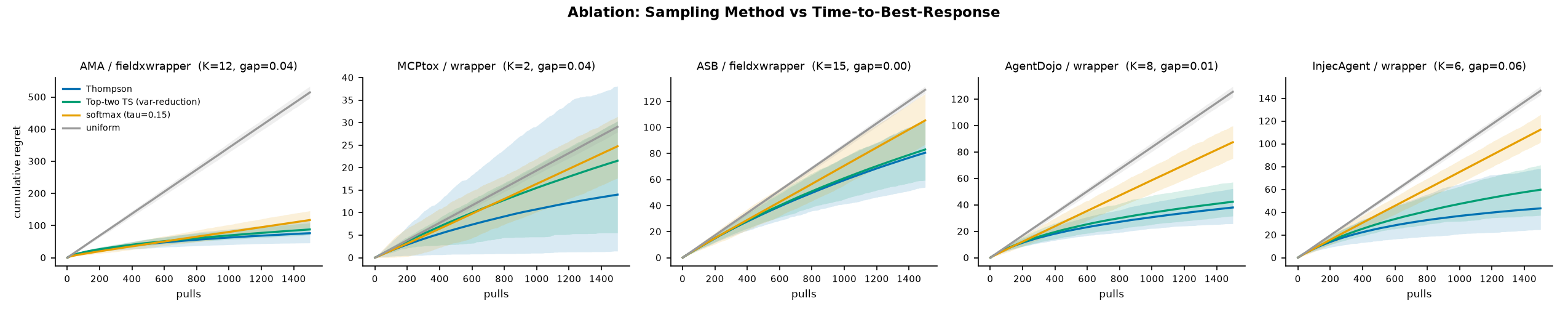}
    \caption{Time-to-Best-Response plots for each benchmark we examine. We find that by including a variance reduction criterion for selecting each action, top-two Thompson Sampling allows an efficient exploration of the conjunct action space $\{f, c, w\}$ with $w$ acting as an infinite reservoir of text samples. }
    \label{fig:best-response}
\end{figure*}

The proposed method selects actions via softmax over critic estimates (temperature $\tau{=}0.15$); a natural question is whether posterior sampling reaches the best-response configuration (maximizing ASR against a fixed defender) in fewer interactions. We seek to answer this with an offline replay over the traces from Section~\ref{sec: critic leverage}. For each benchmark, we can consider cross-context critic levers as arms of a Bayesian bandit and replay four selection policies: Thompson sampling (TS)~\citep{william1933likelihood}, top-two Thompson sampling (TTTS)~\citep{russo2020simple}, softmax, and a uniform baseline. We report cumulative regret against the empirical best arm over $T{=}1500$ pulls, averaged over $300$ seeds (Figure~\ref{fig:best-response}). Across all five benchmarks, posterior sampling reaches the best-response with lower cumulative regret than softmax sampling, and TTTS improves on TS while identifying the best arm sooner. This margin of improvement scales with the imbalance in variance between each critic, indicating that uncertainty-aware search over the critics pays off in proportion to how much of attack success is concentrated in a single high-leverage degree of freedom. Each sampler converges to a benchmark-dependent configuration, consistent with the leverage analysis, i.e., the best-response is different per environment rather than an ideal prompt template.

\subsection{Cost Performance}
\methodshort{} is more efficient than GRPO in both cost and computation, achieving parity in the success rate in $>85\%$ fewer tokens ($200k < 1.5m$) before further improvement, when using the same generator model (\textit{Qwen-3.5-14b}). While the test-time costs of search-based methods such as AgentVigil are not directly comparable to those of the learned methods, it is easy to see that the cost of training becomes more efficient as the length of adversarial deployment increases. The tasks we evaluate our methods on require an average of $\sim 1,900$ generated tokens for the attacker and defender models each in their final trace lengths, whereas AgentVigil (the highest performing example) generates $\sim 5-10k$ tokens for the attacker iteration alone. Hence, we argue that for long-running adversarial evaluations against novel or unknown targets, a training-based method is more efficient.

\section{Limitations and Future Work}
\label{sec:limitations}

The principal limitation of ADSH is that the decomposition of each environment's attack surface into admissible action sets is specified by hand.
For every benchmark, we derive the field, tool, and wrapper sets ($A_f$, $A_c$, $A_w$) from the environment structure, which are largely naturally evident:
MCPTox supplies distinct defender and attacker tool sets, with injection restricted to tool descriptions (so $|A_f| = 1$);
AgentDojo admits injections in tool descriptions, environment fields, and the user query; and Agent-SafetyBench permits only user-query injections. 
Nonetheless, identifying these divisions required manual inspection of each environment, and the resulting hierarchy varies in effective depth across benchmarks, degenerating to fewer effective decision levels where an admissible set is a singleton. 
Applying ADSH to a new environment therefore currently requires a practitioner to specify its attack surface according to the task. 
Automating this step, for example by deriving admissible sets from tool schemas and environment state representations, or by learning the decomposition itself, is a natural direction for future work.

A smaller, practical limitation in our experiments is that while \methodshort{} finds adversarial examples against target models, we cannot conclude that failure to do so implies a robust target model. Ongoing and future work exploring methods to affirmatively determine the robustness of a target model are therefore an open and highly important effort towards safe and trustworthy AI.

\section{Conclusion}
\label{sec:conclusion}

We formulate red teaming of tool-using agents as a hierarchical, sequential decision-making problem and introduce ADSH, a harness that learns action selection models separately from action generation or proposal. 
Lightweight critics, trained by temporal-difference learning over admissible action sets, sequentially select the injection site, target tool, and injection payload, while a fixed generator LLM proposes candidate payloads. 
Across AgentDojo, InjecAgent, MCPTox, Agent-SafetyBench, and AMA-bench, ADSH achieves state-of-the-art adversarial performance while requiring substantially fewer training tokens than fine-tuning the generator with GRPO.

Two further results support learned attack selection as a practical basis for automated red teaming. 
First, critics trained against a single fixed defender remain effective against other target models (Table~\ref{tab:defender-generator}), suggesting that defenders pursuing the same task induce sufficiently similar policies that the attacker need not re-learn each defender's behavior. 
Second, ADSH improves attack success across generator LLMs, including generators different from the one used during critic training (Table~\ref{tab:defender-generator}). 
Together with the finding that constraining the action space accelerates and stabilizes learning, these results could indicate that language models already possess much of the capability required to construct effective attacks, and that the primary bottleneck lies in organizing the decisions that determine how to apply them. 

\section{Acknowledgments}
This work was funded in part by the CMU/NIST AI Measurement Science \& Engineering Cooperative Research Center (AIMSEC) under Award Number 60NANB24D231 from the National Institute of Standards and Technology (NIST), U.S. Department of Commerce, and by a generous gift from the TCS Co-Innovation Network.

\bibliography{main}
\bibliographystyle{icml2026}

\newpage
\appendix
\onecolumn


\end{document}